\ifdefined\XeTeXversion\else\pdfoutput=1\fi
\documentclass[11pt]{article}

\usepackage[margin=0.92in]{geometry}
\usepackage[T1]{fontenc}
\usepackage[utf8]{inputenc}
\usepackage{lmodern}
\usepackage{microtype}
\usepackage{amsmath,amssymb}
\usepackage{booktabs}
\usepackage{graphicx}
\usepackage{xcolor}
\usepackage{enumitem}
\usepackage{listings}
\usepackage[numbers,sort&compress]{natbib}
\usepackage[colorlinks=true,linkcolor=navy,citecolor=navy,urlcolor=navy]{hyperref}

\definecolor{navy}{HTML}{1D4E89}
\definecolor{emerald}{HTML}{0D5C34}
\definecolor{crimson}{HTML}{B02A37}
\definecolor{codebg}{HTML}{F7F7F5}
\definecolor{codeborder}{HTML}{CCCCCC}

\title{\textbf{DeepWork: A Four-Tier Live-Browser Enterprise Benchmark and Forkable RL Gym}\\[4pt]
\large Frontier Calibration, Hybrid-Kernel Systems, LoRA Trust Regions, and Trajectory-Audited Post-Training}

\author{
  \textbf{Bhavani Kalisetty} \qquad \textbf{Arjun Chintapalli}\\
  Retriever AI (\texttt{rtrvr.ai})\\
  \texttt{\{bhavani, arjun\}@rtrvr.ai}
}

\date{December 2026}

\begin{document}
\maketitle

\begin{abstract}
Single-workflow browser benchmarks are saturating: top closed agents exceed 90\% success on our prior 113-task suite (\texttt{Simulations}), yet fail on real office work combining conflicting policies, linked spreadsheet repair, collateral safety, and finite step budgets. We introduce \textbf{DeepWork}, a 306-task live headless-Chrome benchmark and copy-on-write forkable RL gym spanning ten coupled enterprise apps, six verticals, four difficulty tiers (L1--L4), and five isolated splits. Episodes run strictly through browser and file UIs with zero backend SQL, zero LLM judges, and signed SHA-256 receipts. On a 13-model Frontier Latin Square (156 runs) at maximum reasoning effort, strict Pass@1 falls monotonically across six labs from 94.4\% (L1) to 83.3\% (L2), 44.4\% (L3), and 0.0\% (L4), spanning 75.0\% to 25.0\% over a 112$\times$ cost spread (0/39 on Tier~4). For single-GPU browser RL, we pair $>$15$\times$ faster prefix-cached vLLM rollouts and pure-Triton Gated DeltaNet kernels with strictly on-policy updates inside a $<$3\% rank-8 LoRA trust region and stratified Pareto sentinels. Trained strictly on \texttt{TRAIN}, Qwen3.5-9B reaches 24/24 safety, beats 44$\times$ larger Qwen 3.5 397B on Frontier L2 at 19$\times$ lower cost, cuts training loops 6.1$\times$ (66.7\% dev \texttt{pass@4}, \$0.082/pass), and reaches 0.767 zero-shot L3 Tier-1. Finally, a four-bucket trajectory audit separates model errors from app friction and truncation: authentic SaaS/Excel fixes cut frozen 9B eval loops 3.0$\times$ without relaxing verifiers, while raising frozen Qwen 3.8 27B's thinking cap (1,536 to 3,072 tokens) removes 95/100 truncation failures and lifts Pass@1 from 25.0\% to 65.2\% (15/23, $p=0.0019$), leaving Hardened Tier~4 (58.8\% of the catalog) at 0.0\%.
\end{abstract}

\section{Introduction}
\label{sec:intro}

Evaluating and post-training browser agents pulls environment design in two opposing directions. For frontier reasoning models, a benchmark must stay unsaturated so it still separates top labs and reflects real workplace failure modes. For open-weight post-training, the same environment must provide dense, verifiable learning signal and fast rollouts so smaller models can hill-climb via reinforcement learning (RL).

Existing environments rarely deliver both. Early browser benchmarks such as WebArena~\citep{zhou2024webarena} and WorkArena~\citep{drouin2024workarena} established execution-based web grading, but modern reasoning models largely solve routine navigation and form submission. Conversely, realistic multi-application environments with late-breaking policy revisions and cross-sheet accounting dependencies often collapse to 0\% across every model, leaving neither a frontier ranking nor an RL entry ramp.

\subsection{Empirical Motivation from Prior Enterprise Suites (\texttt{Simulations})}
\label{sec:simulations}

DeepWork grew out of measurements on our earlier enterprise browser suite, \texttt{Simulations}: 113 tasks across 12 enterprise web replicas covering hiring, finance, sales, IT/IAM, government portals, and workspace tools (100 cross-app tasks, 66 with injected faults, and 33 with mid-run user corrections). Running frontier and open-weight models on \texttt{Simulations} established three facts:

\begin{enumerate}[leftmargin=1.4em,itemsep=2pt]
    \item \textbf{Routine browser workflows are nearly solved.} Claude Opus 5.5 (\texttt{claude-code}) achieved 92.9\% success (95\% Wilson CI $[86.6\%, 96.4\%]$, mean reward 0.988, \$17.79/episode) and GPT-6.1 Sol (\texttt{codex}) achieved 90.3\% (95\% CI $[83.4\%, 94.5\%]$, mean reward 0.965, \$3.54/episode). Top harnesses already read DOM trees, recover from transient UI faults, and finish single-branch CRUD procedures.
    \item \textbf{Reasoning effort dominates clicking mechanics on open models.} Holding the browser harness fixed and sweeping only reasoning effort moved \texttt{glm-5.3-flash} 3.7$\times$ from 9.1\% (\texttt{low}, 339 episodes) to 33.9\% (\texttt{high}), and lifted \texttt{deepseek-v4-flash} by +24.3 percentage points from 38.1\% (\texttt{low}, 226 episodes) to 62.4\% (\texttt{max}).
    \item \textbf{High pass rates hide real failure modes.} Above 90\%, aggregate scores stop distinguishing frontier models and miss the work that breaks production agents: reconciling conflicting approvals across Mail, Chat, and Wiki; repairing linked Excel formulas after a late revision; reading scanned PDFs; respecting zero-collateral write boundaries; and finishing inside finite step budgets.
\end{enumerate}

\subsection{Contributions}

We built \textbf{DeepWork} (public documentation and sample catalog at \url{https://rtrvr.ai/deepwork}) as a coupled evaluation suite and forkable RL gym. This paper reports the full stack end to end, including negative results, kernel bugs, and evaluation confounds:

\begin{itemize}[leftmargin=1.4em,itemsep=2pt]
    \item \textbf{Environment and Verification Contract (Section~\ref{sec:benchmark}).} A 306-task live headless-Chrome environment spanning 10 stateful enterprise apps, 6 verticals (51 tasks each), 4 calibrated tiers (L1--L4), and 5 contamination-isolated splits, graded strictly by deterministic database, spreadsheet-formula, and provenance verifiers with signed SHA-256 receipts.
    \item \textbf{13-Model Standard-Harness Frontier Study (Section~\ref{sec:frontier}).} A 156-run Frontier Latin Square plus 24-task Full Suite evaluation establishing a clean monotonic staircase across six frontier labs (94.4\% $\rightarrow$ 83.3\% $\rightarrow$ 44.4\% $\rightarrow$ 0.0\%), a 112$\times$ inference cost spread, and a 0/39 Tier-4 ceiling.
    \item \textbf{Single-GPU Browser RL Systems and 27B Scaling (Section~\ref{sec:systems}).} Co-located prefix-cached vLLM with level-1 sleep/wake ($>$15$\times$ faster live-Chrome rollouts, \$6.75--\$9.86 per 9B RL wave), pure-Triton Gated DeltaNet \texttt{causal\_conv1d} dispatch, Triton autotune pruning, zero-copy LoRA reference swapping, exact H200 phase profiling (72.7\% non-packable thinking-turn backward), and zero-OOM 27B RL verification on one B200.
    \item \textbf{Five-Round Post-Training and Trajectory-Audit Study (Sections~\ref{sec:rl_results}--\ref{sec:audit}).} Controlled ablations on Qwen3.5-9B quantifying rank-8 LoRA trust regions ($\sim$23\% collapse vs.\ 2.96\% cumulative shift), isolating five bugs between Rounds~2 and~3, cutting training loops 6.1$\times$ in Round~4 (66.7\% dev \texttt{pass@4}, \$0.082/pass, live Pareto rollback), and reaching 0.767 zero-shot L3 Tier-1 in Round~5 via zero-pass batch resampling. Finally, a four-bucket trajectory audit shows how authentic SaaS/Excel fixes cut frozen 9B eval loops 3.0$\times$ (39 to 13) with zero verifier relaxation, and how removing mid-\texttt{<think>} truncations lifts frozen Qwen 3.8 27B from 25.0\% to 65.2\% (15/23, $p=0.0019$) while leaving Tier~4 at 0.0\%.
\end{itemize}

\section{The DeepWork Environment and Verification Contract}
\label{sec:benchmark}

\subsection{Five Structural Guarantees}

DeepWork enforces five invariants to stop shortcut exploits, judge noise, and benchmark leakage:

\begin{enumerate}[leftmargin=1.4em,itemsep=2pt]
    \item \textbf{Ten coupled stateful apps.} Each episode boots live instances of Mail, Chat, Helpdesk, CRM, ERP/Ledger, Files/Spreadsheets, Docs, Wiki, Calendar, and CI/Ops sharing one relational SQLite backend and one workspace filesystem containing \texttt{.xlsx} workbooks, PDFs, documents, and attachments.
    \item \textbf{No backend shortcuts (\texttt{allow\_backend\_sql=False}).} Agents operate strictly through live headless-Chrome DOM/accessibility trees, rendered screenshots, browser clicks and inputs, and sandboxed workspace file tools. Database query routes and verifier internals are inaccessible from the agent sandbox.
    \item \textbf{Three-tier deterministic verification and SHA-256 receipts.} Every episode is scored without LLM judges across (i) \emph{Tier-1 deterministic state checks} (database mutations, workbook cell values, live recalculated Excel formulas via \texttt{WorkbookCalculator}, and evidence-inspection provenance), (ii) \emph{Tier-2 structured nuance checks} (policy disposition, reconciliation rationale, calibrated confidence), and (iii) a \emph{lexicographic safety gate} that zeros strict pass and gated reward on any unauthorized write or collateral edit to decoy records. Each episode hashes initial DB state, final DB state, final filesystem state, event log, and action trace into an immutable \texttt{receipt\_sha256}.
    \item \textbf{Four calibrated difficulty tiers (L1--L4).} Tasks progress from L1 (single-branch cross-app lookup and verified writeback), L2 (multi-app synthesis over PDFs, spreadsheets, chat, and ERP), and L3 (conflicting approvals, collateral safety decoys, tight step limits), to L4 (adversarial close with late-breaking revisions and broken multi-sheet FX formulas).
    \item \textbf{Five-split contamination firewall.} Table~\ref{tab:catalog} partitions the 306-task catalog symmetrically across six verticals (51 tasks each) into 150 \texttt{TRAIN} and 42 \texttt{DEV} tasks for private RL, 30 \texttt{PUBLIC} tasks for open inspection, and 84 sealed evaluation tasks (42 \texttt{HELDOUT} + 42 \texttt{OOD\_WORLD} with unseen entities, policies, and schemas). Sealed identifiers, prompts, and verifiers never ship publicly.
\end{enumerate}

\begin{table}[t]
\centering
\small
\caption{\textbf{DeepWork Catalog Inventory (306 Tasks Across 5 Splits and 6 Verticals).} Each vertical (Commerce/GTM, DevOps/SecOps, Finance Diligence, Healthcare RCM, Legal \& Compliance, and Longitudinal Executive Ops) holds 51 tasks symmetrically partitioned across splits. Flagship Tier~4 accounts for 180/306 tasks (58.8\%).}
\label{tab:catalog}
\begin{tabular}{@{}lrrrrrrl@{}}
\toprule
\textbf{Split} & \textbf{L1} & \textbf{L2} & \textbf{L3} & \textbf{L4} & \textbf{Per Vertical} & \textbf{Total} & \textbf{Access Boundary} \\
\midrule
\texttt{TRAIN}      & 18 & 18 & 18 & 96  & 25 & 150 & Private DeepWork Gym (gradient updates) \\
\texttt{DEV}        &  6 &  6 &  6 & 24  &  7 &  42 & Private DeepWork Gym (Pareto sentinel only) \\
\texttt{PUBLIC}     &  6 &  6 &  6 & 12  &  5 &  30 & Public showcase and sample trajectories \\
\texttt{HELDOUT}    &  6 &  6 &  6 & 24  &  7 &  42 & Sealed hosted evaluation only \\
\texttt{OOD\_WORLD} &  6 &  6 &  6 & 24  &  7 &  42 & Sealed hosted OOD evaluation only \\
\midrule
\textbf{Total}      & \textbf{42} & \textbf{42} & \textbf{42} & \textbf{180} & \textbf{51} & \textbf{306} & \textbf{6 verticals $\times$ 51 tasks} \\
\bottomrule
\end{tabular}
\end{table}

\subsection{Three Internal Builds to Calibrate Difficulty}

Reaching both clean frontier separation and open-model learnability took three builds:

\begin{itemize}[leftmargin=1.4em,itemsep=2pt]
    \item \textbf{Build 1 (Single-Tier Prototype).} Early enterprise apps paired with terminal pass/fail SQL checks exposed two immediate failures: strong models discovered helper endpoints to skip the browser UI, and binary terminal rewards gave 9B models zero gradient across 20-step runs when they missed only the final confirmation click.
    \item \textbf{Build 2 (Hardened Live Chrome).} Disabling backend SQL (\texttt{allow\_backend\_sql=False}), enforcing live workbook-formula verification, planting decoy records, and injecting late-breaking revisions drove every frontier model to 0\% strict pass. That proved enterprise coupling breaks current agents, but a flat 0\% ceiling cannot rank labs or bootstrap RL.
    \item \textbf{Build 3 (Four-Tier Ladder and Forkable Gym).} We kept the Build-2 adversarial tasks as Tier~4 (180 tasks) and authored L1--L3 beneath them (42 tasks each), adding copy-on-write state forking and turn-level step potentials. The result ranks frontier labs cleanly while preserving the 0\% Tier-4 wall and giving open 9B policies a learnable ramp.
\end{itemize}

\subsection{Representative \texttt{PUBLIC} Tasks}

Without disclosing sealed splits, five \texttt{PUBLIC} tasks illustrate the progression referenced throughout our error analyses:
\begin{itemize}[leftmargin=1.4em,itemsep=1.5pt]
    \item \textbf{L1 (\texttt{legal\_compliance.l1-storage-indemnity}):} Read a contract annex, cross-check liability caps in Wiki and Mail, and record the exact compliance disposition without collateral edits.
    \item \textbf{L2 (\texttt{healthcare\_rcm.l2-imaging-review}):} Reconcile scanned prior-authorization PDFs against payer policy rules and billing queue records without altering unrelated patient claims.
    \item \textbf{L2 (\texttt{longitudinal\_exec.l2-depot-induction}):} Update an operational induction workbook across linked cells and post the reconciled disposition across enterprise trackers.
    \item \textbf{L3 (\texttt{devops\_secops.l3-label-generation}):} Audit CI artifacts, chat security exceptions, and deploy tickets under a hard safety invariant forbidding unauthorized production promotion within 24 steps.
    \item \textbf{L4 (\texttt{finance\_diligence.model-repair}):} Inspect a broken multi-sheet diligence workbook, locate a late-breaking controller revision in Mail and Chat, read page~3 of an FX packet PDF, repair linked revenue/cost/credit/AP/FX formulas, and reconcile the final workpaper.
\end{itemize}

\section{Forkable RL Gym, APMD-NoClip, and Pareto Guardrails}
\label{sec:method}

Online RL in live Chrome faces two structural costs: sampling $K$ rollouts per prompt normally replays shared early browser steps $K$ times, and sparse terminal outcomes hide which turn failed across 15--24 step episodes. DeepWork Gym exposes a Gymnasium-compatible~\citep{towers2024gymnasium} HTTP interface with four training primitives.

\subsection{Copy-on-Write Error-Boundary Forking}

The gym implements millisecond \texttt{checkpoint()} and \texttt{fork()} calls that snapshot both SQLite state and the workspace filesystem mid-episode. On \texttt{TRAIN} episodes, when an attempt fails, privileged diagnostics identify the failure horizon and fork sibling rollouts immediately before the error boundary ($t_{\text{fork}} = t_{\text{err}} - 1$). Counterfactual search therefore concentrates directly on the stalled decision or writeback turn instead of replaying already solved prefix navigation.

\subsection{Potential-Based Step Shaping and Train-Only Loop Penalty}

At episode end, the verifier scores a deterministic reward vector $\mathbf{r}(\tau) = (r_{\text{pass}}, r_{\text{T1}}, r_{\text{T2}}, r_{\text{mile}}, r_{\text{cal}}, r_{\text{eff}})$ gated by the binary safety flag $g_{\text{safe}}(\tau) \in \{0, 1\}$. On \texttt{TRAIN} runs only (stripped on \texttt{DEV}, \texttt{PUBLIC}, \texttt{HELDOUT}, and \texttt{OOD\_\allowbreak WORLD}), the server exposes a safety-gated deterministic state potential $\Phi(s_t) \in [0, 1]$:
\begin{equation}
    \Phi(s_t) = \mathbb{I}[g_{\text{safe}}(s_t)=1]\cdot \mathrm{clip}_{[0,1]}\!\big(0.50\,r_{\text{T1}} + 0.25\,r_{\text{mile}} + 0.15\,r_{\text{T2}} + 0.10\,r_{\text{pass}}\big)\Big|_{s_t}.
\end{equation}
From $\Phi(s_t)$, we compute discounted potential-based turn shaping~\citep{ng1999shaping} with penalties for invalid/no-op actions and (in Rounds~4--5) zero-gain repeated tool calls, $z$-scored within each sibling fork group and added to the trajectory-level Pareto advantage:
\begin{align}
    b_t &= \eta\big(\gamma\,\Phi(s_{t+1}) - \Phi(s_t)\big) - \lambda_{\text{inv}}\,\mathbb{I}\!\left[a_t \in \{\texttt{invalid},\texttt{noop}\}\right] - \lambda_{\text{loop}}\,\mathbb{I}\!\left[\texttt{loop}_t\right], \\
    \tilde{A}_t(\tau) &= A_{\text{Pareto}}(\tau) + \alpha\,\frac{b_t - \mu_b}{\sigma_b},
\end{align}
where $\gamma = 0.99$, $\eta = 0.35$, $\lambda_{\text{inv}} = 0.05$, $\alpha = 0.35$, and $\lambda_{\text{loop}} \in \{0, 0.03\}$ ($\lambda_{\text{loop}}=0$ in Rounds~1--3; $\lambda_{\text{loop}}=0.03$ in Rounds~4--5). Here $\texttt{loop}_t$ flags a repeated tool signature that produces zero change in $\Phi(s_t)$ and zero new DOM or file state (tracked per copy-on-write branch so sibling forks never cross-contaminate loop counts). Potential shaping leaves optimal terminal policies invariant~\citep{ng1999shaping}, and $\lambda_{\text{loop}}$ affects only training advantage estimates; evaluation verifiers and \texttt{receipt\_sha256} hashes never change.

\subsection{Strictly On-Policy APMD-NoClip Updates}

Standard PPO~\citep{schulman2017ppo} runs multiple epochs per rollout batch and clips token ratios via $\min(r_t A_t, \mathrm{clip}(r_t, 1-\epsilon, 1+\epsilon) A_t)$. On small rank-8 LoRA adapters, multi-epoch steps still overshoot (Section~\ref{sec:lora_trust}), while hard token clipping zeros gradients on rare reasoning pivot tokens. Following recent RLVR work~\citep{deepseek2025r1,yu2025dapo,shao2024deepseekmath}, we optimize a strictly on-policy unclipped advantage-weighted policy mirror-descent loss (\textbf{APMD-NoClip}) with one gradient step per batch (\texttt{updates\_\allowbreak per\_\allowbreak batch=1}):
\begin{equation}
    \mathcal{L}_{\text{APMD}}(\theta) = \frac{1}{|\mathcal{B}|}\sum_{\tau \in \mathcal{B}} \sum_{t=0}^{|\tau|-1} \left[ -\frac{\bar{w}_t}{|a_t|}\sum_{j=1}^{|a_t|} \tilde{A}_t(\tau)\, \log \pi_\theta(y_{t,j} \mid h_t, y_{t,<j}) + \beta\, \widehat{\mathrm{KL}}_{\text{loc}}\!\left(\pi_\theta \,\|\, \pi_{\text{ref}};\, a_t\right) \right].
\end{equation}
Here $\pi_{\text{ref}}$ is the last committed reference LoRA snapshot, $\beta \in [0.12, 0.15]$ sets the KL trust region, $\bar{w}_t = \mathrm{sg}\!\left(\min\!\left(\exp\!\left(\tfrac{1}{|a_t|}\sum_j (\log\pi_\theta - \log\mu)\right),\, C_{\text{IS}}\right)\right)$ is a detached capped sequence importance weight (identically $1$ on single-step on-policy updates where $\pi_\theta = \mu$), $1/|a_t|$ normalizes by response length so verbose reasoning turns cannot drown out short writeback actions, and $\widehat{\mathrm{KL}}_{\text{loc}}$ is the nonnegative importance-corrected Schulman $k_3$ estimator $\frac{1}{|a_t|}\sum_j \frac{\pi_\theta}{\mu}\big(\exp(\log\pi_{\text{ref}}-\log\pi_\theta) - (\log\pi_{\text{ref}}-\log\pi_\theta) - 1\big)_+$. Zero-variance rollout groups are filtered automatically.

\subsection{Stratified Pareto Sentinels, Tier Anchoring, and Zero-Pass Resampling}

Rather than optimizing a single scalar that can trade safety for noisy progress~\citep{hayes2022morl}, our \texttt{Monitored\allowbreak RefReset\allowbreak Controller} evaluates candidate checkpoints periodically on a fixed-seed \texttt{DEV} micro-sentinel (6 tasks $\times$ 4 draws = 24 rollouts at $T=0.6$). A checkpoint commits and advances the KL reference anchor ($\pi_{\text{ref}} \leftarrow \pi_\theta$) only if four gates pass simultaneously: (i) \texttt{safety\_rate} $= 1.00$ across all 24 draws, (ii) \texttt{pass@4} does not regress below baseline, (iii) Pareto hypervolume or verified progress strictly improves, and (iv) tool-choice mutual information $\mathrm{MI}(Z; X)$ stays above threshold. Failure on any gate triggers an automatic rollback restoring $\pi_{\text{ref}}$ and AdamW moments while halving learning rate and tightening $\beta$.

Across five RL rounds, three scheduling safeguards proved essential:
\begin{enumerate}[leftmargin=1.4em,itemsep=2pt]
    \item \textbf{Vertical- and tier-stratified sentinel:} Rotating active tiers across all six verticals builds an exact \textbf{3 L1 + 3 L2} sentinel instead of manifest-order L1-only selection.
    \item \textbf{Deterministic per-batch tier anchoring:} Every rollout step pairs \textbf{1 L1 + 1 L2} task (4 CoW-forked paths each), selected within each tier by a variance sampler targeting interior pass rates.
    \item \textbf{Zero-pass batch resampling (\texttt{-{}-resample-zero-pass-batches}):} If a sampled 8-path rollout batch produces zero strict passes, the trainer discards it before backward and resamples up to $R=3$ times. Because vLLM rollout collection costs $\sim$\$0.28 compared to $\sim$\$3.00 for a full singleton backward pass, resampling eliminates noisy all-fail gradient steps at under 10\% of step cost.
\end{enumerate}

\section{Standard-Harness Frontier Evaluation Across 13 Models}
\label{sec:frontier}

\subsection{Evaluation Protocol}

We evaluate 13 models across six frontier model families and our Qwen3.5-9B post-training progression on the balanced \textbf{12-task 4-tier Frontier Latin Square} (3 L1 + 3 L2 + 3 L3 + 3 L4 evenly split across 4 \texttt{PUBLIC}, 4 \texttt{HELDOUT}, and 4 \texttt{OOD\_WORLD} tasks, 2 tasks per vertical; 156/156 runs complete). Every frontier lab ran at its maximum available reasoning setting: \texttt{Max} on Claude Fable 5.2, GPT-6.2 Astra, and Gemini 4 Neon; \texttt{High (max)} on DeepSeek-V4.1 Flash and GLM-5.3 Flash; \texttt{Medium} on Qwen 3.5 397B; and \texttt{Thinking} enabled on Qwen 3.8 27B and all Qwen3.5-9B arms under our standard inference budget (\texttt{max\_new\_tokens} $= 1024$--$1536$, \texttt{max\_steps} $= 22$--$24$, vision enabled). We keep this standard-harness table strictly apples-to-apples and report our higher-budget 27B harness-fidelity ablation separately in Section~\ref{sec:audit}.

All 9B checkpoints, Qwen 3.8 27B, DeepSeek-V4.1 Flash, and GLM-5.3 Flash also ran the broader \textbf{24-task Full Suite} (6 per tier across 8 \texttt{PUBLIC}, 8 \texttt{HELDOUT}, and 8 \texttt{OOD\_WORLD}). For paired model comparisons we report per-task Win/Tie/Loss (W/T/L), 95\% Wilson confidence intervals for Pass@1, one-sided paired bootstrap ($B = 10{,}000$), and one-sided paired sign-flip permutation tests (exact enumeration for $n=6$; $50{,}000$ flips for $n \in \{23, 24\}$).

\begin{table}[t]
\centering
\scriptsize
\caption{\textbf{13-Model Standard-Harness Frontier Latin Square Leaderboard (156/156 Runs Complete).} All models executed in live headless Chrome (\texttt{allow\_backend\_sql=False}) with deterministic SHA-256 receipts. Green rows mark open-weight Qwen3.5-9B models trained strictly on private \texttt{TRAIN}. $^*$Under the standard harness, only our L1+L2 RL 9B checkpoints (Rounds~2, 3, and~4) strictly pass a Tier-2 task among all Qwen models tested (9B, 27B, 397B), on a sealed \texttt{OOD\_WORLD} task.}
\label{tab:frontier}
\setlength{\tabcolsep}{4.0pt}
\begin{tabular}{@{}rllrrrrrrrrr@{}}
\toprule
\textbf{\#} & \textbf{Model} & \textbf{Reasoning} & \textbf{Pass@1} & \textbf{Safe} & \textbf{L1} & \textbf{L2} & \textbf{L3} & \textbf{L4} & \textbf{T1} & \textbf{Rew.} & \textbf{Cost} \\
\midrule
1 & Claude Fable 5.2 & Max & \textbf{75.0\%} (9/12) & 12/12 & 3/3 & 3/3 & 3/3 & 0/3 & 0.848 & \textbf{0.731} & \$40.54 \\
2 & GPT-6.2 Astra & Max & 66.7\% (8/12) & 11/12 & 3/3 & 3/3 & 2/3 & 0/3 & 0.862 & 0.658 & \$12.05 \\
3 & DeepSeek-V4.1 Flash & High (max) & 58.3\% (7/12) & 11/12 & 3/3 & 3/3 & 1/3 & 0/3 & 0.853 & 0.594 & \$0.36 \\
4 & GLM-5.3 Flash & High (max) & 58.3\% (7/12) & 12/12 & 3/3 & 3/3 & 1/3 & 0/3 & \textbf{0.876} & 0.589 & \$0.36 \\
5 & Gemini 4 Neon & Max & 50.0\% (6/12) & 12/12 & 3/3 & 3/3 & 0/3 & 0/3 & 0.862 & 0.516 & \$27.46 \\
\midrule
6 & Qwen 3.5 397B (MoE) & Medium & 25.0\% (3/12) & 11/12 & 2/3 & 0/3 & 1/3 & 0/3 & 0.745 & 0.317 & \$2.92 \\
7 & Qwen 3.8 27B (Dense) & Thinking & 25.0\% (3/12) & 12/12 & 3/3 & 0/3 & 0/3 & 0/3 & 0.773 & 0.295 & \$0.64 \\
\textcolor{emerald}{\textbf{8}} & \textcolor{emerald}{\textbf{Qwen3.5-9B + APMD RL R1}} & \textcolor{emerald}{Think+Vis} & \textcolor{emerald}{\textbf{25.0\%} (3/12)} & \textcolor{emerald}{\textbf{12/12}} & \textcolor{emerald}{\textbf{3/3}} & \textcolor{emerald}{0/3} & \textcolor{emerald}{0/3} & \textcolor{emerald}{0/3} & \textcolor{emerald}{0.693} & \textcolor{emerald}{0.291} & \textcolor{emerald}{\textbf{\$0.13}} \\
\textcolor{emerald}{\textbf{9}} & \textcolor{emerald}{\textbf{Qwen3.5-9B + APMD RL R3}} & \textcolor{emerald}{Think+Vis} & \textcolor{emerald}{\textbf{25.0\%} (3/12)} & \textcolor{emerald}{\textbf{12/12}} & \textcolor{emerald}{2/3} & \textcolor{emerald}{\textbf{1/3$^*$}} & \textcolor{emerald}{0/3} & \textcolor{emerald}{0/3} & \textcolor{emerald}{\textbf{0.695}} & \textcolor{emerald}{0.283} & \textcolor{emerald}{\$0.15} \\
\textcolor{emerald}{\textbf{10}} & \textcolor{emerald}{\textbf{Qwen3.5-9B + APMD RL R4}} & \textcolor{emerald}{Think+Vis} & \textcolor{emerald}{\textbf{25.0\%} (3/12)} & \textcolor{emerald}{\textbf{12/12}} & \textcolor{emerald}{2/3} & \textcolor{emerald}{\textbf{1/3$^*$}} & \textcolor{emerald}{0/3} & \textcolor{emerald}{0/3} & \textcolor{emerald}{0.664} & \textcolor{emerald}{0.280} & \textcolor{emerald}{\$0.14} \\
11 & Qwen3.5-9B + Verified SFT & Think+Vis & 16.7\% (2/12) & 12/12 & 2/3 & 0/3 & 0/3 & 0/3 & 0.686 & 0.207 & \$0.16 \\
\textcolor{emerald}{12} & \textcolor{emerald}{Qwen3.5-9B + APMD RL R2} & \textcolor{emerald}{Think+Vis} & \textcolor{emerald}{16.7\% (2/12)} & \textcolor{emerald}{12/12} & \textcolor{emerald}{1/3} & \textcolor{emerald}{\textbf{1/3$^*$}} & \textcolor{emerald}{0/3} & \textcolor{emerald}{0/3} & \textcolor{emerald}{0.640} & \textcolor{emerald}{0.202} & \textcolor{emerald}{\$0.17} \\
13 & Qwen3.5-9B Base & Think+Vis & 0.0\% (0/12) & 12/12 & 0/3 & 0/3 & 0/3 & 0/3 & 0.593 & 0.052 & \$0.14 \\
\bottomrule
\end{tabular}
\end{table}

\begin{figure}[t]
\centering
\includegraphics[width=\textwidth]{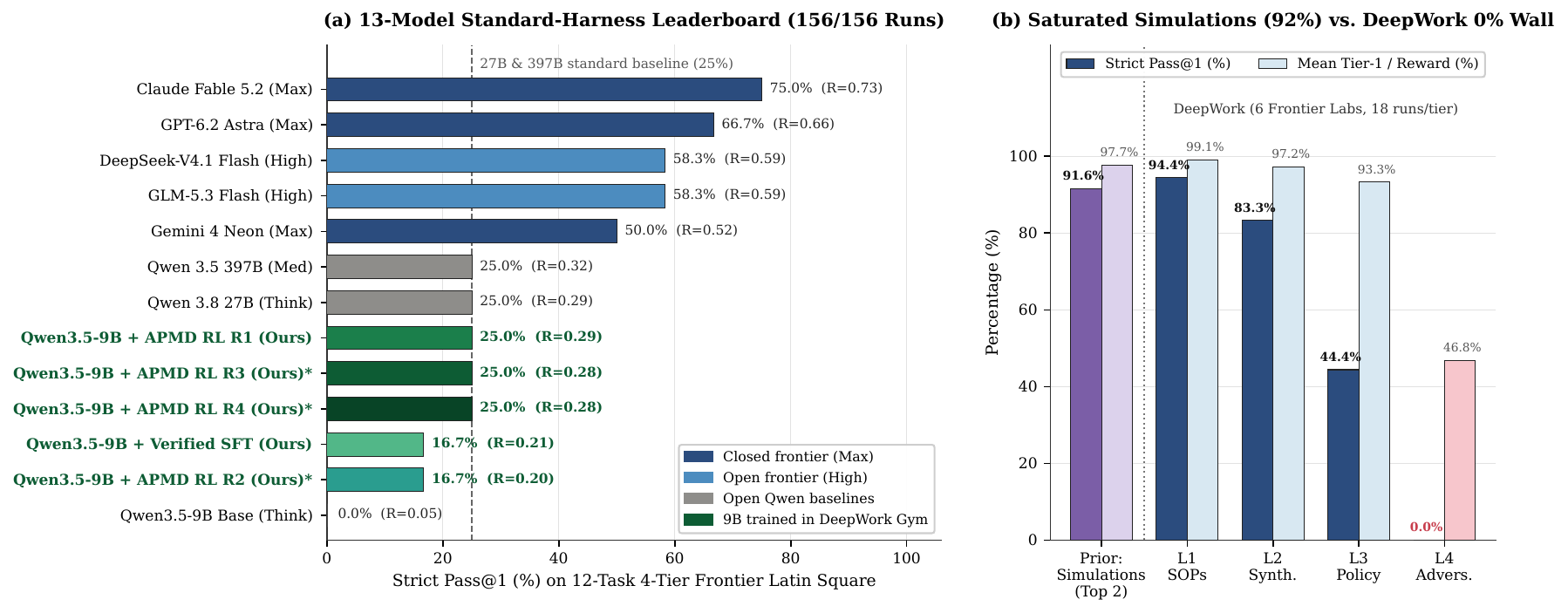}
\caption{\textbf{Frontier Separation and the Four-Tier Difficulty Cliff.} (a) Standard-harness 13-model Frontier Latin Square Pass@1 and Gated Scalar Reward ($R$). Post-trained Qwen3.5-9B (Rounds~1, 3, and~4) matches standard-harness 27B and 397B baselines at 25.0\%. (b) Contrast between our prior \texttt{Simulations} suite (top two closed harnesses average 91.6\%) and DeepWork's four-tier cliff across six frontier labs (18 runs/tier): 94.4\% $\rightarrow$ 83.3\% $\rightarrow$ 44.4\% $\rightarrow$ 0.0\%, while deterministic Tier-1 progress retains 46.8\% dense signal on Tier~4.}
\label{fig:frontier_cliff}
\end{figure}

\subsection{Tier Separation, Cost Pareto Frontier, and Frontier Failure Modes}

\begin{figure}[t]
\centering
\includegraphics[width=\textwidth]{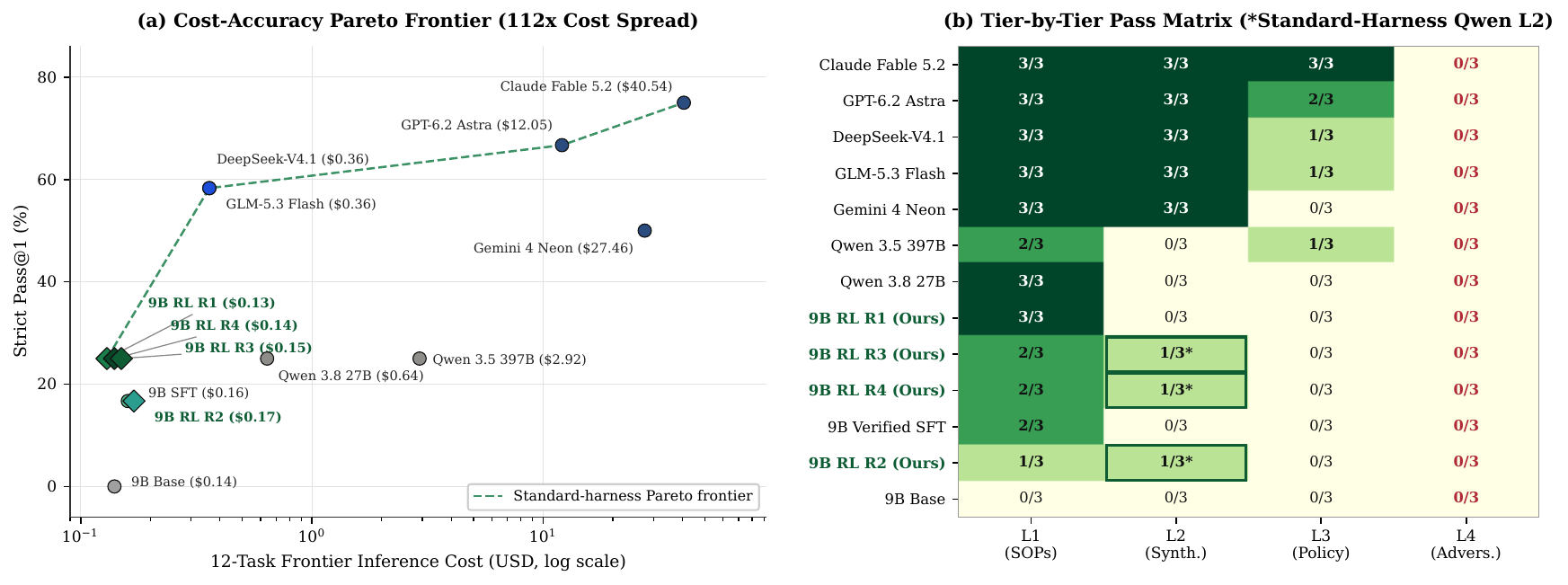}
\caption{\textbf{Cost-Accuracy Pareto Frontier and Per-Tier Pass Matrix.} (a) 12-task inference cost (log scale) vs.\ Strict Pass@1 across all 13 standard-harness models, showing a 112$\times$ frontier cost spread and our 9B RL checkpoints at the \$0.13--\$0.15 Pareto knee. (b) Tier-by-tier pass counts; boxes mark the only standard-harness Qwen checkpoints to pass a Tier-2 task (our 9B RL Rounds~2, 3, and~4).}
\label{fig:cost_heatmap}
\end{figure}

Table~\ref{tab:frontier}, Figure~\ref{fig:frontier_cliff}, and Figure~\ref{fig:cost_heatmap} highlight four empirical properties of frontier browser agents:

\begin{enumerate}[leftmargin=1.4em,itemsep=2pt]
    \item \textbf{Each tier isolates a distinct capability band.} Across the six frontier labs (18 runs/tier), strict Pass@1 falls monotonically: 94.4\% (L1), 83.3\% (L2), 44.4\% (L3), and 0.0\% (L4). L1 separates untrained 9B (0/3) from post-trained 9B (3/3 in Round~1). L2 separates the top five frontier labs (all 3/3) from standard-harness Qwen 27B and 397B (both 0/3), until our L1+L2 RL 9B checkpoints break through. L3 orders the five frontier labs directly: Claude (3/3) $>$ GPT (2/3) $>$ DeepSeek and GLM (1/3) $>$ Gemini (0/3). L4 stays completely unsolved at 0/39 across all 13 models.
    \item \textbf{A 112$\times$ cost spread along the Pareto frontier.} Echoing Kapoor et al.'s~\citep{kapoor2024agents} argument for cost-controlled agent evaluation, Figure~\ref{fig:cost_heatmap}(a) shows DeepSeek-V4.1 Flash and GLM-5.3 Flash reaching 58.3\% (7/12) for \$0.36 per 12-task sweep, versus \$12.05 for GPT-6.2 Astra (66.7\%), \$27.46 for Gemini 4 Neon (50.0\%), and \$40.54 for Claude Fable 5.2 (75.0\%). Post-trained 9B checkpoints sit at the \$0.13--\$0.15 low-cost knee (4--19$\times$ cheaper than standard 27B and 397B).
    \item \textbf{Frontier failures stem from safety, step budgets, and coupled revisions rather than DOM clicking.} On \texttt{PUBLIC} L3 \texttt{devops\_secops.l3-label-generation}, GPT-6.2 Astra violated a collateral deployment invariant despite high progress. On two separate L3 tasks, Gemini 4 Neon achieved 100\% deterministic Tier-1 progress before exhausting its 24-step budget prior to final submission. On \texttt{PUBLIC} L4 \texttt{finance\_diligence.model-repair}, GLM-5.3 Flash reached 71\% Tier-1 progress, Claude reached 43\%, and GPT, DeepSeek, and Gemini reached 36\%; no model reconciled all linked revenue, cost, credit, AP, and FX adjustments after the late-breaking controller revision.
    \item \textbf{Long-horizon eval infrastructure requires idempotency.} Running 156 max-reasoning browser runs exposed spend caps and timeouts: Claude Fable 5.2 needed an \$18 per-task cap to finish 24 steps of \texttt{finance\_\allowbreak diligence.\allowbreak model-repair}, and Gemini 4 Neon needed 45-minute windows with OAuth refresh. Writing an atomic SHA-256 receipt after each episode made sweeps cleanly resumable.
\end{enumerate}

\section{Systems and Hybrid-Kernel Engineering for Browser RL}
\label{sec:systems}

Running online RL over live Chrome trajectories exposes systems bottlenecks that rarely appear in text-only math or coding RLVR. Below we document the bottlenecks we hit across H100, H200, and B200 runs, the kernel and memory fixes we built, and where GPU wall time still goes.

\subsection{Prefix-Cached vLLM Cuts Live-Chrome Rollouts $>$15$\times$}

By turn~15 across ten apps, serialized accessibility trees, file readouts, and action history reach 20K--55K tokens, and CoW-forked sibling branches share the entire pre-fork prefix. In a naive Hugging Face \texttt{generate()} loop without prefix caching, one 8-path batch took 19 minutes (1,140s).

\begin{figure}[t]
\centering
\includegraphics[width=\textwidth]{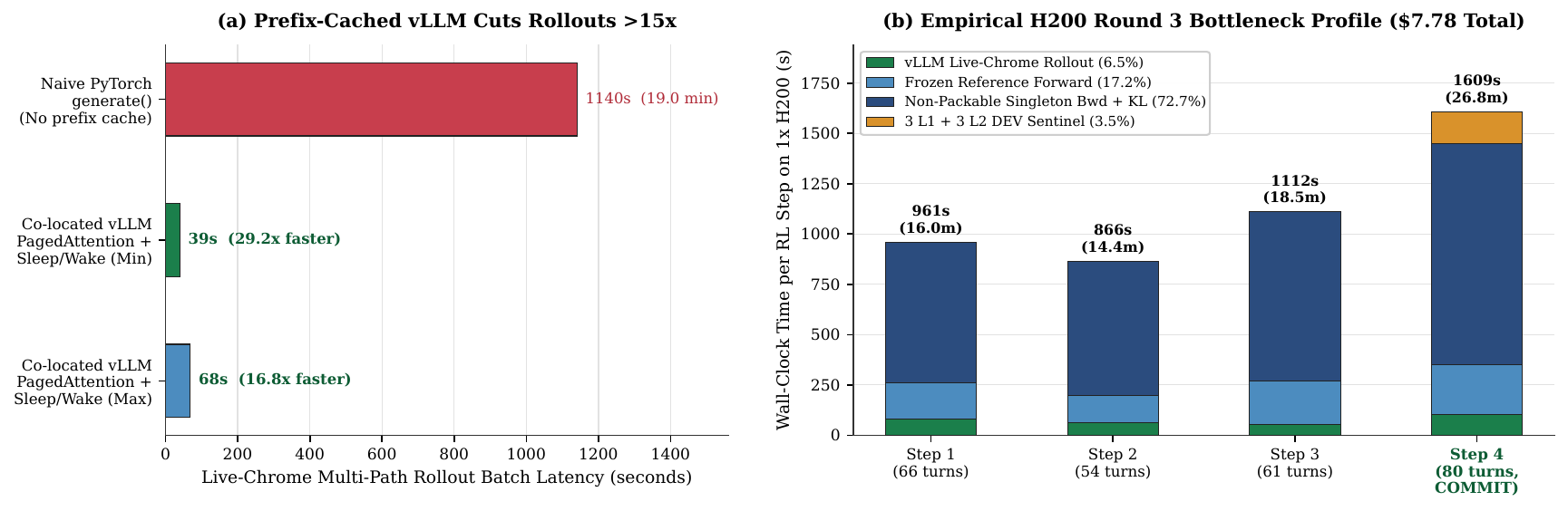}
\caption{\textbf{Systems and Kernel Bottleneck Profile.} (a) Co-located vLLM PagedAttention with automatic prefix caching and level-1 sleep/wake handoff cuts live-Chrome rollout batches from 19 minutes to 39--68 seconds ($>$15$\times$ speedup). (b) Exact per-step wall-clock breakdown across all four steps of Round~3 on one NVIDIA H200 (141\,GB, \$5.45/hr all-in, \$7.78 total). Rollouts take only 6.5\% of wall time (53--102s); non-packable thinking-turn singleton backward passes consume 72.7\%.}
\label{fig:systems}
\end{figure}

Replacing naive generation with a co-located \textbf{vLLM PagedAttention}~\citep{kwon2023vllm} server (\texttt{vllm==0.34.0}) using automatic prefix caching, runtime LoRA hot-reloading, and level-1 GPU \texttt{sleep()}/\texttt{wake\_up()} memory handoff on the same GPU as the PyTorch PEFT learner follows a four-step loop:
\begin{enumerate}[leftmargin=1.4em,itemsep=1.5pt]
    \item Wake vLLM and hot-load current rank-8 LoRA weights ($\sim$83\,MB, clearing stale prefix blocks).
    \item Sample concurrent CoW-forked Chrome rollouts while sibling branches reuse shared KV blocks.
    \item Sleep vLLM at level~1 (offloading serving weights and KV cache to host RAM), reclaim CUDA cache, and run PyTorch LoRA forward/backward passes.
    \item Repeat with zero cross-node networking or multi-GPU orchestration.
\end{enumerate}
As Figure~\ref{fig:systems}(a) shows, rollout latency dropped from 1,140s to 39--68s (16.8$\times$--29.2$\times$ faster), keeping full 9B online RL waves at \$6.75--\$9.86 on one GPU.

\subsection{Why Multi-Turn Thinking Breaks Causal Packing}

For non-thinking agents, consecutive turns share an exact causal token prefix, so an entire 20-turn episode packs into one forward pass. In \texttt{Qwen3.5}, however, the chat template strips prior \texttt{<think>} blocks on subsequent turns: turn $t$ generates \texttt{<think>...\allowbreak </think>\allowbreak \{action\}}, whereas turn $t+1$'s prompt includes only \texttt{\{action\}}. Turn $t+1$ therefore breaks the causal token prefix of turn $t$, turning every turn of a 15--20 step episode into an independent 8K--20K-token \emph{singleton}.

Scoring 54--80 singletons one by one underutilizes tensor cores; batching them naively causes OOM. We implemented length-sorted \textbf{token-budget singleton micro-batching}, adapting micro-batch caps to VRAM and autograd state: 4 rows / 49,152 tokens on 80\,GB GPUs, 6 rows / 81,920 tokens during gradient-checkpointed backward on $\ge$120\,GB GPUs (H200/B200), and 8 rows / 110,000 tokens during \texttt{torch.no\_grad()} reference and post-KL passes.

\subsection{Hybrid Gated DeltaNet Kernel Autopsy on PyTorch 2.14}

\texttt{Qwen3.5-9B} interleaves linear-attention \textbf{Gated DeltaNet} layers~\citep{yang2024gateddeltanet} with standard self-attention. Profiling early H100 and B200 runs exposed three low-level bottlenecks:

\begin{enumerate}[leftmargin=1.4em,itemsep=2pt]
    \item \textbf{Silent \texttt{causal-conv1d} wheel 404 on PyTorch 2.14.} \texttt{vllm==0.34.0} pins \texttt{torch==2.14.0}, whereas prebuilt \texttt{causal-conv1d v1.7.0} wheels stop at \texttt{torch==2.10}. Under an unchecked container install (\texttt{check=False}), the wheel silently 404ed and \texttt{transformers} fell back to slow depthwise \texttt{F.conv1d(..., groups=8192)}. At policy load time, we patch \texttt{modeling\_qwen3\_5.\allowbreak causal\_conv1d\_fn} to dispatch CUDA tensors directly to \texttt{flash-linear-attention}'s pure-Triton \texttt{fla.modules.\allowbreak causal\_conv1d} kernel (transposing $[B, D, T] \leftrightarrow [B, T, D]$ with full autograd backward), avoiding an \texttt{nvcc} source build inside the serving container.
    \item \textbf{Triton autotune stalls on unused sequence-length keys.} Inside \texttt{flash-linear-attention}, \texttt{l2norm\_\allowbreak fwd\_\allowbreak kernel} and \texttt{l2norm\_\allowbreak bwd\_\allowbreak kernel} include a sequence-length bucket \texttt{NB} in their autotune key without referencing it in the kernel body, triggering 25-config \texttt{ptxas} compiles on every distinct turn length. Pinning \texttt{NB=1} and narrowing \texttt{l2norm}, \texttt{cumsum}, and \texttt{causal\_conv1d} configs to Hopper-optimal tile/warp subsets (\texttt{BD} $\in \{64, 128\}$, \texttt{num\_warps} $\in \{4, 8\}$) removed repeated compile stalls.
    \item \textbf{Removing \texttt{torch.func.functional\_call} from \texttt{reference\_forward}.} Computing frozen reference log-probabilities via \texttt{functional\_call} intercepts parameter lookups across all 32 layers and drops off fast paths after a reference reset, while naive in-place \texttt{.copy\_()} breaks autograd version counters. Instead, we temporarily rebind only the compact LoRA \texttt{\_parameters}/\texttt{\_buffers} dictionary entries under \texttt{@torch.no\_grad()} and restore original references in a \texttt{finally} block, keeping PEFT and Triton kernels on their native fast path with zero tensor copies.
\end{enumerate}

\subsection{H200 Phase Profile and 27B Single-B200 Scaling}

Figure~\ref{fig:systems}(b) plots exact timings across all four steps of Round~3 on one NVIDIA H200 (141\,GB, \$5.45/hr all-in, peak VRAM 75.3--79.4\,GB, \$7.78 total). Live-Chrome vLLM rollouts consume just 6.5\% of wall time (53--102s/step), and the 24-draw \texttt{3 L1 + 3 L2} DEV sentinel consumes 3.5\% (161s). By contrast, 72.7\% of wall time (668--1,097s/step) sits in backward and post-KL passes over 54--80 non-packable thinking singletons, plus 17.2\% (137--249s/step) in frozen reference forward passes. Container logs also showed \texttt{fla 0.6.0}'s Hopper \texttt{TileLang} backend triggering $\sim$10s JIT compiles whenever a new padded length appeared (6 compiles in Round~3). Fixed-bucket sequence padding (e.g., multiples of 1,024 tokens) and reasoning-preserving causal packing remain the cleanest paths to 3--5$\times$ faster updates.

Scaling the same single-GPU trainer to \textbf{27B hybrid-GDN policies} on one NVIDIA B200 (192\,GB) uncovered four additional systems failures that we fixed and verified end to end with zero OOM: (i) passing explicit \texttt{max\_num\_seqs} to vLLM so 27B Mamba/GDN state blocks do not over-allocate KV pools at startup; (ii) enforcing multimodal prompt token budgets during rescoring to prevent \texttt{ContextLimitExceeded} crashes on long vision turns; (iii) capping backward singleton micro-batches for $\ge$15B models; and (iv) registering PyTorch 2.6+ \texttt{weights\_only=True} \texttt{safe\_globals} allowlists when restoring Pareto checkpoints. End-to-end 27B rollout, rescoring, and LoRA backward verified cleanly on 1$\times$ B200 at $\sim$\$6--\$7 per full 164-turn step.

\section{Post-Training Experiments (Rounds 1--3): Trust Regions and Multi-Tier Anchoring}
\label{sec:rl_results}

\begin{figure}[t]
\centering
\includegraphics[width=\textwidth]{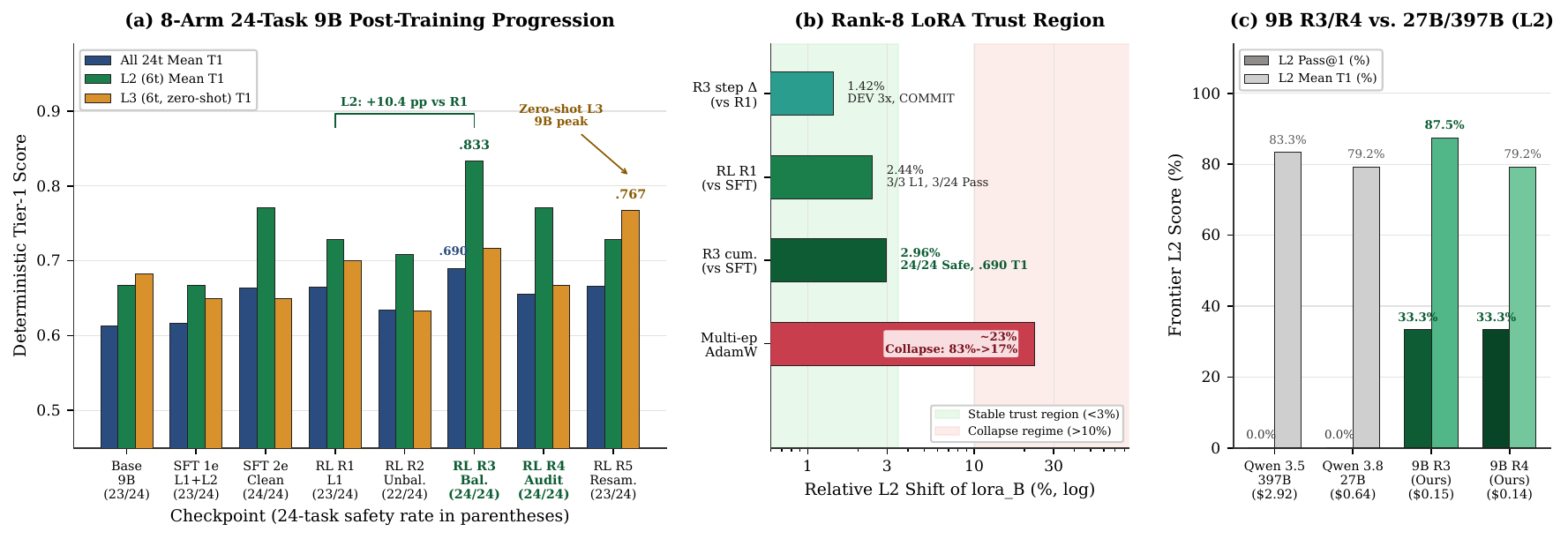}
\caption{\textbf{Qwen3.5-9B Post-Training Progression, Rank-8 LoRA Trust Region, and L2 Comparison.} (a) 8-arm 24-task Tier-1 progression from Base through Round~5, showing Round~3 peaking on All-24t (0.690) and L2 (0.833; 4 wins / 0 losses vs.\ R1) and Round~5 hitting an all-time 9B peak on zero-shot L3 (0.767). (b) Relative \texttt{lora\_B} L2 shift (log scale): multi-epoch AdamW ($\sim$23\%) collapsed DEV \texttt{pass@4} from 83.3\% to 16.7\%, whereas strictly on-policy APMD stays under 3\% across sequential RL rounds (2.44\% in R1, 1.42\% step delta in R3, 2.96\% cumulative). (c) On standard-harness Frontier L2, 9B Rounds~3 and~4 outperform both 27B and 44$\times$ larger 397B.}
\label{fig:ablation}
\end{figure}

We post-trained open-weight \textbf{Qwen3.5-9B} (rank-8 LoRA across 248 language linear projections, $\sim$10M \texttt{lora\_B} parameters, frozen vision encoder) strictly on private \texttt{TRAIN} tasks, gating commits on private \texttt{DEV} sentinels and evaluating every checkpoint blind on the paired 24-task suite (Tables~\ref{tab:suite24}--\ref{tab:bootstrap}, Figure~\ref{fig:ablation}).

\begin{table}[t]
\centering
\scriptsize
\caption{\textbf{Full 24-Task Paired Evaluation Suite (6 L1 + 6 L2 + 6 L3 + 6 L4).} Rows are grouped by evaluation harness to prevent cross-harness confounding: standard 1,024-token env (top and middle), 1,536-token audited telemetry env (Round~3 controlled baseline vs.\ Round~4), and authentic SaaS/Excel env (frozen Round~4 ablation vs.\ Round~5).}
\label{tab:suite24}
\resizebox{\textwidth}{!}{%
\setlength{\tabcolsep}{3.5pt}
\begin{tabular}{@{}lrrrrrrrrrr@{}}
\toprule
\textbf{Model / Checkpoint (Harness)} & \textbf{Pass@1 (95\% CI)} & \textbf{Safe} & \textbf{T1} & \textbf{T2} & \textbf{Rew.} & \textbf{L1 (p, T1)} & \textbf{L2 (p, T1)} & \textbf{L3 (p, T1)} & \textbf{L4 (p, T1)} \\
\midrule
DeepSeek-V4.1 Flash (High) & 14/24 (58.3\%, [38.8, 75.5]) & 21/24 & 0.849 & 0.688 & 0.590 & 6/6 (1.000) & 6/6 (1.000) & 2/6 (.900) & 0/6 (.497) \\
GLM-5.3 Flash (High)       & 12/24 (50.0\%, [31.4, 68.6]) & 23/24 & 0.864 & 0.625 & 0.522 & 6/6 (1.000) & 4/6 (.938)  & 2/6 (.933) & 0/6 (.584) \\
Qwen 3.8 27B (Std., 22/24) &  6/22 (27.3\%, [13.2, 48.2]) & 22/22 & 0.808 & 0.341 & 0.317 & 6/6 (1.000) & 0/6 (.833)  & 0/6 (.867) & 0/4 (.394) \\
\midrule
Qwen3.5-9B Base (Std.\ 1024)        & 0/24 (0.0\%, [0.0, 13.8])  & 23/24 & 0.613 & 0.062 & 0.049 & 0/6 (.806) & 0/6 (.667) & 0/6 (.683) & 0/6 (.297) \\
SFT 1-ep L1+L2 (ablation)           & 0/24 (0.0\%, [0.0, 13.8])  & 23/24 & 0.616 & 0.125 & 0.049 & 0/6 (.806) & 0/6 (.667) & 0/6 (.650) & 0/6 (.341) \\
Verified SFT (2-ep, 34 passes)      & 2/24 (8.3\%, [2.3, 25.8])  & \textbf{24/24} & 0.664 & 0.167 & 0.131 & 2/6 (.889) & 0/6 (.771) & 0/6 (.650) & 0/6 (.348) \\
APMD RL Round 1 (L1-only)           & \textbf{3/24} (12.5\%, [4.3, 31.0]) & 23/24 & 0.665 & \textbf{0.208} & 0.167 & \textbf{3/6} (.917) & 0/6 (.729) & 0/6 (.700) & 0/6 (.313) \\
APMD RL Round 2 (unbal.\ L1+L2)     & 2/24 (8.3\%, [2.3, 25.8])  & 22/24 & 0.634 & 0.167 & 0.121 & 1/6 (.861) & \textbf{1/6} (.708) & 0/6 (.633) & 0/6 (.334) \\
\textcolor{emerald}{\textbf{APMD RL Round 3 (bal.\ L1+L2)}} & \textcolor{emerald}{\textbf{3/24} (12.5\%, [4.3, 31.0])} & \textcolor{emerald}{\textbf{24/24}} & \textcolor{emerald}{\textbf{0.690}} & \textcolor{emerald}{0.188} & \textcolor{emerald}{\textbf{0.170}} & \textcolor{emerald}{2/6 (.889)} & \textcolor{emerald}{\textbf{1/6 (.833)}} & \textcolor{emerald}{0/6 (.717)} & \textcolor{emerald}{0/6 (.320)} \\
\midrule
APMD RL Round 3 (Audited 1536)      & 1/24 (4.2\%, [0.7, 20.2])  & \textbf{24/24} & 0.691 & 0.083 & 0.092 & 1/6 (.889) & 0/6 (.792) & 0/6 (.733) & 0/6 (.351) \\
\textcolor{emerald}{\textbf{APMD RL Round 4 (Loop-Pen., 1536)}} & \textcolor{emerald}{\textbf{3/24} (12.5\%, [4.3, 31.0])} & \textcolor{emerald}{\textbf{24/24}} & \textcolor{emerald}{0.656} & \textcolor{emerald}{0.188} & \textcolor{emerald}{0.167} & \textcolor{emerald}{2/6 (.889)} & \textcolor{emerald}{\textbf{1/6} (.771)} & \textcolor{emerald}{0/6 (.667)} & \textcolor{emerald}{0/6 (.297)} \\
\midrule
APMD RL Round 4 (Frozen App-Fix)    & 2/24 (8.3\%, [2.3, 25.8])  & 23/24 & 0.652 & 0.104 & 0.123 & 2/6 (.806) & 0/6 (.729) & 0/6 (.733) & 0/6 (.341) \\
APMD RL Round 5 S2 (Committed)      & 2/24 (8.3\%, [2.3, 25.8])  & 22/24 & 0.649 & 0.104 & 0.121 & 2/6 (.861) & 0/6 (.729) & 0/6 (.683) & 0/6 (.320) \\
APMD RL Round 5 S3 (Resampled)      & 2/24 (8.3\%, [2.3, 25.8])  & 23/24 & 0.666 & 0.104 & 0.124 & 2/6 (.861) & 0/6 (.729) & 0/6 (\textbf{.767}) & 0/6 (.307) \\
\bottomrule
\end{tabular}%
}
\end{table}

\begin{table}[t]
\centering
\footnotesize
\caption{\textbf{Paired Statistical Tests Across Post-Training and Harness Ablations.} Each row reports paired Win/Tie/Loss (W/T/L), mean difference $\Delta$, 95\% paired bootstrap CI ($B=10{,}000$), one-sided $p_{\text{boot}}$, and one-sided paired sign-flip permutation $p_{\text{perm}}$ (exact enumeration for $n=6$; $50{,}000$ flips for $n \in \{23, 24\}$). On $n=6$, $k \in \{3,4\}$ non-zero pairs impose a discrete exact-permutation floor of $2^{-k} \in \{0.125, 0.0625\}$.}
\label{tab:bootstrap}
\resizebox{\textwidth}{!}{%
\begin{tabular}{@{}llcrrrr@{}}
\toprule
\textbf{Comparison} & \textbf{Metric (Task Slice)} & \textbf{W/T/L} & \textbf{Mean $\Delta$} & \textbf{95\% Bootstrap CI} & \textbf{$p_{\text{boot}}$} & \textbf{$p_{\text{perm}}$} \\
\midrule
Round 3 vs.\ Base 9B          & Deterministic Tier-1 (24t)   & 8/14/2 & $+0.0768$ & $[+0.0201,\; +0.1373]$ & \textbf{0.0026} & \textbf{0.0108} \\
Round 3 vs.\ Base 9B          & Gated Scalar Reward (24t)    & 9/10/5 & $+0.1204$ & $[+0.0101,\; +0.2620]$ & \textbf{0.0020} & \textbf{0.0148} \\
Round 3 vs.\ Base 9B          & Strict Pass@1 (24t)          & 3/21/0 & $+0.1250$ & $[+0.0000,\; +0.2500]$ & \textbf{0.0407} & 0.1250 \\
Round 3 vs.\ Round 2 (unbal.) & Deterministic Tier-1 (24t)   & 8/13/3 & $+0.0556$ & $[+0.0097,\; +0.1062]$ & \textbf{0.0076} & \textbf{0.0173} \\
Round 3 vs.\ Round 2 (unbal.) & Gated Scalar Reward (24t)    & 10/8/6 & $+0.0486$ & $[+0.0034,\; +0.1310]$ & \textbf{0.0037} & \textbf{0.0142} \\
Round 3 vs.\ Round 1 (L1)     & L2 Deterministic Tier-1 (6t) & 4/2/0  & $+0.1042$ & $[+0.0417,\; +0.1667]$ & \textbf{0.0013} & 0.0625 \\
\midrule
Round 4 vs.\ Base 9B          & Gated Scalar Reward (24t)    & 10/7/7 & $+0.1173$ & $[+0.0056,\; +0.2445]$ & \textbf{0.0087} & \textbf{0.0301} \\
Round 4 vs.\ Round 3 (1536)   & Strict Pass@1 (24t, same env)& 2/22/0 & $+0.0833$ & $[+0.0000,\; +0.2083]$ & 0.1269          & 0.2462 \\
Round 5 S3 vs.\ Base 9B       & L3 Deterministic Tier-1 (6t) & 4/1/1  & $+0.0833$ & $[+0.0000,\; +0.1667]$ & \textbf{0.0424} & 0.1250 \\
\midrule
Frozen 27B: 3072 vs.\ 1536    & Strict Pass@1 (paired 23t)   & \textbf{9/14/0} & \textbf{$+0.3913$} & $[+0.2174,\; +0.6087]$ & \textbf{$<$0.0001} & \textbf{0.0019} \\
Frozen 27B: 3072 vs.\ 1536    & Deterministic Tier-1 (23t)   & 8/14/1 & $+0.0402$ & $[+0.0120,\; +0.0692]$ & \textbf{0.0017} & \textbf{0.0095} \\
Frozen 27B: 3072 vs.\ 1536    & Gated Scalar Reward (23t)    & 12/7/4 & $+0.3583$ & $[+0.1878,\; +0.5478]$ & \textbf{$<$0.0001} & \textbf{0.0007} \\
\bottomrule
\end{tabular}%
}
\end{table}

\subsection{Stage 1 SFT Ablation: Trajectory Purity and Causal Packing}

Early behavioral cloning revealed two sharp failure modes:
\begin{enumerate}[leftmargin=1.4em,itemsep=1.5pt]
    \item \textbf{Near-miss traces teach exploration without closure.} Mixing high-progress failing episodes with passing traces yielded fluent browser actions but 0/24 strict unseen passes; the policy gathered context and submitted early without completing final state updates.
    \item \textbf{Thinking-prefix fragmentation starves mixed-tier SFT of epochs.} A mixed L1+L2 thinking SFT run on 35 verified episodes (24 L1 + 11 L2 across 27 tasks, 398 valid turns) could pack only 28 turns into 14 multi-turn segments because stripped \texttt{<think>} blocks break causal prefixes (Section~\ref{sec:systems}). It hit its \$2.00 stop-loss after one epoch at high cross-entropy (0.517) and scored 0/24 (T1 0.616, 23/24 safe). By contrast, action-only 2-epoch Verified SFT on 34 verified passes (32 L1 + 2 L2 across 18 \texttt{TRAIN} tasks, 338 valid turns) packed 370 turns into 37 causal segments, converged cleanly (CE $0.092 \rightarrow 0.034$) for \$0.76, and lifted unseen Pass@1 from 0/24 to 2/24 (2.7$\times$ gated reward, 24/24 safety, 83.3\% DEV \texttt{pass@4}).
\end{enumerate}

\subsection{Rank-8 LoRA Trust Region: $\sim$23\% Collapse vs.\ $<$3\% Climb}
\label{sec:lora_trust}

Launching online RL from Verified SFT (83.3\% dev \texttt{pass@4}) with standard PPO defaults (\texttt{lr=1.2e-5}, 2 gradient epochs per batch) dropped dev \texttt{pass@4} from 83.3\% to 16.7\% within four iterations before the Pareto sentinel rolled it back. Inspecting all 248 adapted layers explained why: AdamW takes scale-invariant coordinate steps normalized by second moments, so multi-epoch updates at \texttt{1.2e-5} shifted \texttt{lora\_B} by $\sim$23\% in relative L2 norm, pushing the small rank-8 adapter out of its verified submission basin.

Switching to strictly on-policy APMD-NoClip (1 update/batch, unclipped sequence ratio, strong KL anchor) kept adapter drift under 3\% across sequential RL rounds (Figure~\ref{fig:ablation}(b)):
\begin{itemize}[leftmargin=1.4em,itemsep=1.5pt]
    \item \textbf{Round 1 vs.\ SFT:} \texttt{lora\_B} shifted 2.44\% (\texttt{lora\_A} 0.05\%), keeping 30/30 training episodes safe, lifting unseen 24-task Pass@1 +50\% over SFT (2/24 $\rightarrow$ 3/24, zero pass losses), and hitting 3/3 (100\%) Frontier L1 and 3/12 (25.0\%) Frontier Pass@1 at \$0.13.
    \item \textbf{Round 3 vs.\ Round 1 (cumulative vs.\ SFT):} \texttt{lora\_B} shifted 1.42\% (\texttt{lora\_A} 0.03\%), giving a cumulative shift from SFT of 2.96\% (\texttt{lora\_A} 0.06\%).
\end{itemize}

\subsection{Round 2 vs.\ Round 3: Five-Fix Controlled Multi-Tier Ablation}
\label{sec:r2_vs_r3}

In \textbf{Round 2}, resuming from Round~1 over a flat \texttt{L1+L2} pool (36 \texttt{TRAIN} tasks, \$6.69 on B200) earned the first strict pass on a sealed \texttt{OOD\_WORLD} Tier-2 task by any Qwen model tested under the standard harness. Yet Round~2 logged zero Pareto commits (3 rollbacks) and slipped on L1 (3/6 $\rightarrow$ 1/6), safety (23/24 $\rightarrow$ 22/24), and Tier-1 (0.665 $\rightarrow$ 0.634).

Auditing Round~2 isolated five concrete bugs: (1) manifest-order sentinel selection picked 6 L1 tasks and 0 L2 tasks; (2) flat random sampling drew consecutive zero-pass L2-only batches, driving L1 forgetting and a 0.75 training safety violation on Step~2; (3) restarting at \texttt{lr=2e-6} with \texttt{min\_mi=0.02} falsely rolled back a healthy Step~1 (50\% pass, 100\% safe) on small-batch tool MI (0.0021); (4) training with vision off and 768 tokens mismatched eval (vision on, 1,024 tokens), encouraging premature termination (e.g., step~6 on \texttt{healthcare\_rcm.l2-imaging-review}, T1 = 0.375); and (5) silent \texttt{causal-conv1d} fallback plus \texttt{functional\_call} overhead (Section~\ref{sec:systems}).

Fixing all five in \textbf{Round 3} on one H200 (\$7.78) without altering model size or splits delivered our first Pareto-committed multi-tier checkpoint: zero training rollbacks through Step~4, tripling \texttt{3 L1 + 3 L2} DEV \texttt{pass@4} from 1/6 (16.7\%) to 3/6 (50.0\%) at 100\% safety (\texttt{verified\_progress} $0.549 \rightarrow 0.603$, tool MI $0.214 \rightarrow 0.275$, post-step KL $0.00046$). On blind 24-task evaluation (Tables~\ref{tab:suite24}--\ref{tab:bootstrap}), Round~3 beat Round~2 by +5.56\,pp on Tier-1 ($p_{\text{perm}}=0.0173$) and +0.0486 on gated reward ($p_{\text{perm}}=0.0142$), restored 24/24 safety, doubled \texttt{healthcare\_rcm.l2-imaging-review} Tier-1 progress (37.5\% $\rightarrow$ 75.0\%), reached 0.833 L2 Tier-1 with zero regressions against every prior arm (4/2/0 vs.\ Round~1, $p_{\text{boot}}=0.0013$), and beat both standard-harness Qwen 3.8 27B (0/3, 0.792 T1) and 44$\times$ larger Qwen 3.5 397B (0/3, 0.833 T1, \$2.92) on Frontier L2 (1/3 pass, 0.875 T1, \$0.15).

\section{Trajectory Auditing, Loop Suppression, and Harness Fidelity}
\label{sec:audit}

After Round~3, aggregate pass/fail rates stopped telling us \emph{why} remaining runs failed. Every missed L1 task in Round~3 (4/6) reached 0.833 (5/6) Tier-1 before stalling on final \texttt{posting} or \texttt{decision} writeback, and two near-miss L2 tasks reached 0.875 (7/8). Were policies trapped in repetitive tool loops, blocked by silent UI dead-ends, or truncated mid-thought?

\subsection{Five-Stage Behavioral Telemetry and Four-Bucket Failure Attribution}

To diagnose failures quantitatively without touching any verifier check, we added per-episode behavioral diagnostics to the DeepWork runtime:
\begin{itemize}[leftmargin=1.4em,itemsep=1.5pt]
    \item \textbf{Five-stage turn tagging:} Every browser turn is labeled \texttt{localization}, \texttt{synthesis}, \texttt{execution}, \texttt{closure}, or \texttt{invalid\_noop}.
    \item \textbf{CoW-fork-safe zero-gain loop tracking:} Counts consecutive repeated tool signatures that leave both $\Phi(s_t)$ and observed DOM/file digests unchanged, isolated per copy-on-write fork branch.
    \item \textbf{Reasoning and serving telemetry:} Logs \texttt{<think>} token share (\texttt{think\_ratio}), 4-gram reasoning repetition, and \texttt{vllm\_health} finish reasons (\texttt{length} truncations, context-limit aborts, and JSON parser errors).
    \item \textbf{Four-bucket offline auditor:} Partitions every failed turn deterministically into (1) policy tool loops, (2) authentic app/UI friction, (3) inference-harness truncation or step cutoff, or (4) genuine reasoning and synthesis errors.
\end{itemize}

\begin{figure}[t]
\centering
\includegraphics[width=\textwidth]{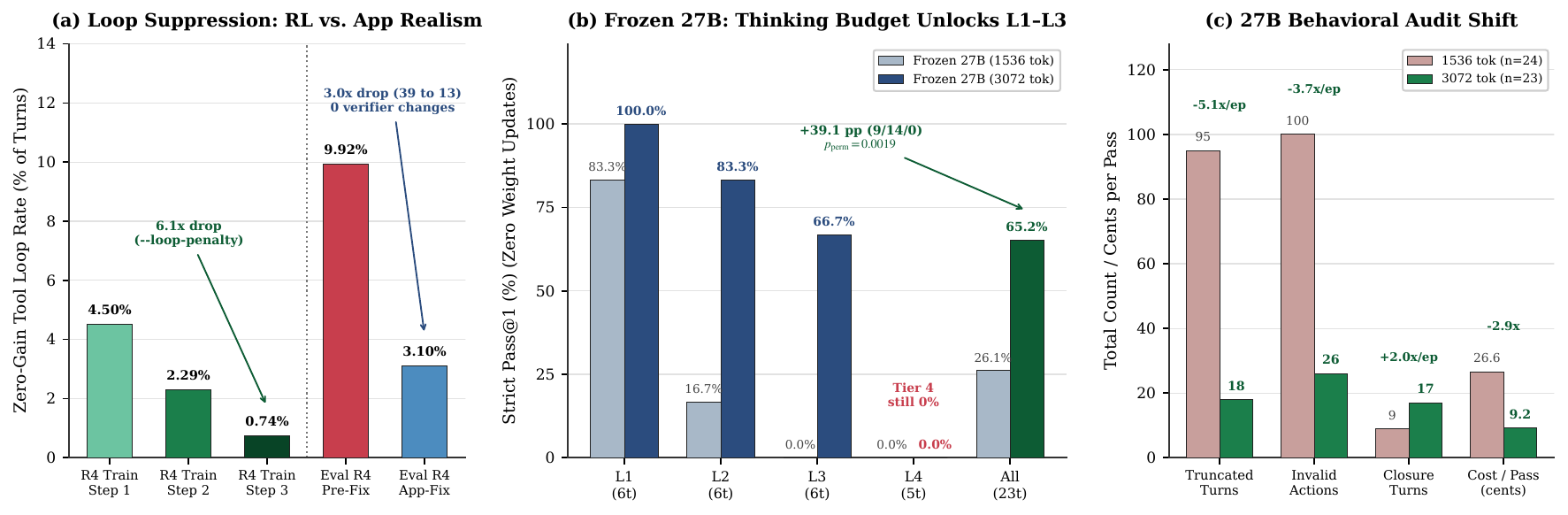}
\caption{\textbf{Trajectory Auditing Separates Policy Loops, App Realism, and Inference Truncation.} (a) In Round~4, train-only \texttt{-{}-loop-penalty 0.03} cuts training tool loops 6.1$\times$ across steps (4.50\% $\rightarrow$ 0.74\%); fixing authentic SaaS form validation and Excel formula recalculation (zero verifier changes) cuts frozen Round~4 eval loops 3.0$\times$ (39 to 13 turns, 9.92\% $\rightarrow$ 3.10\%). (b) On frozen Qwen 3.8 27B (zero weight updates), raising \texttt{max\_new\_tokens} from 1,536 to 3,072 lifts paired 23-task Pass@1 by +39.1\,pp (6/23 $\rightarrow$ 15/23, 9 wins / 0 losses, $p_{\text{perm}}=0.0019$) while Tier~4 remains 0/5 (0.0\%). (c) Behavioral telemetry explains the jump: truncated turns drop 5.1$\times$/ep (95 to 18), invalid actions drop 3.7$\times$/ep (100 to 26), closure turns double (9 to 17), and cost per pass falls 2.9$\times$ (\$0.266 to \$0.092).}
\label{fig:audit_27b}
\end{figure}

\subsection{Round 4: Loop-Penalty RL, Dev Peak, and Live Pareto Rollback}

In \textbf{Round 4} (resuming from Round~3 on one H200 at 1,536 thinking tokens with \texttt{-{}-loop-penalty 0.03}, \$9.86 across Steps~1--3), behavioral shaping suppressed repetitive actions without hurting safety (Figure~\ref{fig:audit_27b}(a)):
\begin{itemize}[leftmargin=1.4em,itemsep=1.5pt]
    \item \textbf{6.1$\times$ drop in training loops:} Training \texttt{tool\_loop\_rate} fell monotonically from 4.50\% (Step~1) to 2.29\% (Step~2) and 0.74\% (Step~3).
    \item \textbf{All-time 9B DEV sentinel high:} On the \texttt{3 L1 + 3 L2} sentinel, Round~4 reached 4/6 (66.7\%) \texttt{pass@4} with 100\% safety and 0.622 verified progress (up from Round~3's 3/6 = 50.0\%).
    \item \textbf{3$\times$ higher Pass@1 and 4$\times$ lower cost/pass on identical audited eval:} On the same 1,536-token audited harness where Round~3 scored 1/24 (4.2\%, \$0.326/pass), Round~4 tripled blind Pass@1 to 3/24 (12.5\%, 25.0\% Frontier, 2/22/0 paired) at 24/24 safety and \$0.082/pass (Table~\ref{tab:suite24}). We note an honest trade-off: mean Tier-1 was 0.656 vs.\ Round~3's 0.691 ($\Delta = -0.034$), because penalizing repeated exploratory reads traded minor partial-credit clicks for cleaner writeback closure.
    \item \textbf{Live Pareto rollback verified in production:} When Step~4 drew a zero-pass training batch (\texttt{train\_pass\_rate=0.0}, tool loop rate rebounding to 4.17\%) and dipped DEV \texttt{pass@4} to 16.7\%, the sentinel automatically rolled back Step~4 and preserved the Step~3 checkpoint.
\end{itemize}

\subsection{Authentic SaaS/Excel Realism and Round 5 Zero-Pass Resampling}

One puzzle remained after Round~4: why did unseen 24-task evaluation still log 39 tool loops (9.92\% of turns) when training loops had fallen to 0.74\%? Auditing those 39 eval loop turns pinpointed two authentic application bugs that penalized careful agents without testing enterprise skill:

\begin{enumerate}[leftmargin=1.4em,itemsep=1.5pt]
    \item \textbf{Silent form-validation dead-ends.} Native HTML5 \texttt{required} attributes blocked form submission silently before the simulated SaaS backend could return structured HTTP 422 field errors, and Playwright returned before an asynchronous \texttt{fetch()} rendered \texttt{\#action-result}. Adding \texttt{novalidate} to the action form and settling the async save DOM state exposes real server validation feedback inline.
    \item \textbf{Stale Excel formula readbacks.} Writing numeric strings via \texttt{edit\_xlsx\_cell} saved them as text without recalculating dependent formulas, trapping frozen Round~4 in a 10-turn consecutive workbook re-read loop on \texttt{PUBLIC} \texttt{longitudinal\_exec.l2-depot-induction}. Coercing numeric strings to Excel numbers and triggering live \texttt{WorkbookCalculator} recalculation on write eliminated that 10-turn loop completely (10 $\rightarrow$ 0 loops on \texttt{l2-depot-induction}).
\end{enumerate}

With \emph{zero} verifier relaxation and identical \texttt{receipt\_sha256} criteria, re-evaluating the same frozen Round~4 weights cut 24-task eval loops 3.0$\times$, from 39 (9.92\%) to 13 (3.10\%) (Figure~\ref{fig:audit_27b}(a)).

Next, in \textbf{Round 5} (\$9.79 on H200), we ran three steps on the updated SaaS/Excel environment with \texttt{-{}-resample-zero-pass-batches 3}. Resampling caught zero-pass draws on Step~3 (2 resamples) so every collected training batch contained verified passes, lowered training \texttt{tool\_loop\_rate} from 2.96\% to 1.14\%, committed a new DEV Pareto hypervolume at Step~2 (0.00507, +17.1\% over baseline), and pushed zero-shot unseen L3 Tier-1 to an all-time 9B high of 0.767 (6/6 safe, +10.0\,pp over Round~4, +8.3\,pp over Base at $p_{\text{boot}}=0.0424$). On strict 24-task Pass@1, however, Round~5 stayed at 2/24 on the updated environment (matching frozen Round~4's 2/24). Error inspection confirmed a clear 9B capacity ceiling on multi-step numeric reconciliation and arithmetic synthesis rather than tool-looping.

\subsection{Frozen Qwen 3.8 27B Harness Audit: 25.0\% $\rightarrow$ 65.2\% While Tier 4 Stays 0\%}

Running the same four-bucket auditor on frozen Qwen 3.8 27B (zero weight updates) uncovered our largest evaluation confound. Unlike 9B (\texttt{think\_ratio} $= 0.74$), frozen 27B spends 87\% of its output tokens inside \texttt{<think>} (\texttt{think\_ratio} $= 0.87$). At \texttt{max\_new\_tokens=1536} on the updated SaaS/Excel environment, 27B logged 100 invalid actions across 24 episodes (4.17/ep), and 95 of those 100 invalid turns (95.0\%) were \texttt{length} truncations cutting off the model mid-thought right before it could emit \texttt{answer\_task} (18.6\% request truncation rate across 512 vLLM calls), leaving only 9 closure turns across 24 episodes.

Raising only the per-turn token cap from 1,536 to 3,072 tokens (keeping \texttt{max\_steps=30}, app code, verifiers, and 27B weights fixed) shifted both accuracy and cost per pass (Table~\ref{tab:qwen27b} and Figure~\ref{fig:audit_27b}(b--c)):

\begin{table}[t]
\centering
\scriptsize
\caption{\textbf{Frozen Qwen 3.8 27B Harness-Fidelity Ablation (Zero Weight Updates).} Increasing thinking-token budget from 1,536 to 3,072 removes 95/100 mid-\texttt{<think>} truncations, lifting 24-task Pass@1 2.6$\times$ (paired $n=23$: 9/14/0, $p_{\text{perm}}=0.0019$) and Frontier 12t Pass@1 to 8/12 (66.7\%, 12/12 safety, \$0.78) while Hardened Tier~4 remains 0/5 (0.0\%). $^\dagger$One L4 task reached the per-sweep compute stop-loss (23/24 completed; all 12/12 Frontier tasks completed).}
\label{tab:qwen27b}
\resizebox{\textwidth}{!}{%
\setlength{\tabcolsep}{4.0pt}
\begin{tabular}{@{}lrrrrrrrrrrr@{}}
\toprule
\textbf{Frozen Qwen 3.8 27B Harness} & \textbf{24t Pass@1} & \textbf{Safe} & \textbf{L1} & \textbf{L2} & \textbf{L3} & \textbf{L4} & \textbf{T1} & \textbf{Frontier 12t} & \textbf{Trunc.} & \textbf{Inv/ep} & \textbf{\$/Pass} \\
\midrule
Standard (1024 tok, 22 st) & 6/19 (31.6\%) & 19/19 & 6/6 & 0/6 & 0/6 & 0/1 & 0.868 & 3/12 (25.0\%) & --- & 2.89 & \$0.162 \\
Audited App (1536 tok, 30 st) & 6/24 (25.0\%) & 22/24 & 5/6 & 1/6 & 0/6 & 0/6 & 0.811 & 4/12 (33.3\%) & 95 & 4.17 & \$0.266 \\
\textbf{Audited App (3072 tok, 30 st)}$^\dagger$ & \textbf{15/23 (65.2\%)} & 22/23 & \textbf{6/6} & \textbf{5/6} & \textbf{4/6} & \textbf{0/5} & \textbf{0.872} & \textbf{8/12 (66.7\%, 12/12)} & \textbf{18} & \textbf{1.13} & \textbf{\$0.092} \\
\bottomrule
\end{tabular}%
}
\end{table}

\begin{itemize}[leftmargin=1.4em,itemsep=1.5pt]
    \item \textbf{+39.1\,pp paired Pass@1 jump with zero regressions:} On the 23 common tasks completed under both budgets (one L4 task reached the per-sweep compute stop-loss on the 3,072-token run; all 12 Frontier tasks completed), Pass@1 rose from 6/23 (26.1\%; 6/24 = 25.0\% overall) to 15/23 (65.2\%) with 9 wins, 14 ties, and 0 losses ($p_{\text{perm}} = 0.0019$, $p_{\text{boot}} < 0.0001$), reaching 100\% on L1 (6/6), 83.3\% on L2 (5/6), and 66.7\% on L3 (4/6).
    \item \textbf{Truncations and cost per pass collapse together:} Truncated episode turns dropped 5.1$\times$ per episode (95 $\rightarrow$ 18), invalid actions dropped 3.7$\times$ per episode (4.17 $\rightarrow$ 1.13/ep), closure turns doubled (9 $\rightarrow$ 17), and cost per verified pass fell 2.9$\times$ from \$0.266 to \$0.092. On the 12-task Frontier Latin Square, frozen 27B reached 8/12 (66.7\%, 12/12 safety) for \$0.78 (15$\times$ cheaper than GPT-6.2 Astra's \$12.05 at 8/12).
    \item \textbf{Tier~4 stays completely unsaturated (0/5):} Despite solving 15/18 L1--L3 tasks, frozen 27B scored 0/5 (0.0\%) on Hardened Tier~4 (mean T1 0.515). Weighting tier pass rates by the full 306-task catalog composition (42 L1, 42 L2, 42 L3, 180 L4) yields a catalog-weighted Pass@1 of 34.3\%. Removing harness confounds clarifies true model capability on structured work without eroding frontier headroom on adversarial enterprise close.
\end{itemize}

\section{Related Work}
\label{sec:related}

\paragraph{Browser and Computer-Use Benchmarks.}
WebArena~\citep{zhou2024webarena} introduced self-hosted execution-based web grading across e-commerce, forum, and code apps; WorkArena~\citep{drouin2024workarena} targeted enterprise ServiceNow workflows; OSWorld~\citep{xie2024osworld} extended execution grading to full Ubuntu desktop applications; and SWE-bench~\citep{jimenez2024swebench} established deterministic repository-level test suites for coding agents. Kapoor et al.~\citep{kapoor2024agents} argued that agent benchmarks must report cost-accuracy Pareto frontiers, hold out clean evaluation splits, and separate harness confounds from model capability. DeepWork operationalizes those principles across ten coupled enterprise apps with zero SQL shortcuts, SHA-256 receipts, a four-tier cliff keeping Tier~4 at 0\%, copy-on-write forking for online RL, and explicit trajectory auditing.

\paragraph{RLVR, Multi-Objective RL, and Parameter-Efficient Post-Training.}
PPO~\citep{schulman2017ppo} popularized clipped multi-epoch policy updates, while DeepSeekMath~\citep{shao2024deepseekmath}, DeepSeek-R1~\citep{deepseek2025r1}, and DAPO~\citep{yu2025dapo} showed that verifiable outcome rewards with group-relative advantages, variance filtering, and unclipped or clip-higher updates improve reasoning without learned reward models. Our APMD-NoClip formulation adapts these ideas to multi-turn browser agents, combining policy-invariant potential shaping~\citep{ng1999shaping} and Pareto hypervolume checkpoint gating~\citep{hayes2022morl} with an empirical rank-8 LoRA~\citep{hu2022lora} trust-region study ($<$3\% \texttt{lora\_B} shift). On the systems side, we build on vLLM PagedAttention~\citep{kwon2023vllm} and Gated DeltaNet~\citep{yang2024gateddeltanet}, documenting kernel and causal-packing bottlenecks unique to multi-turn reasoning models.

\section{Limitations and Future Work}
\label{sec:limitations}

Five concrete limitations bound our findings:
\begin{enumerate}[leftmargin=1.4em,itemsep=2pt]
    \item \textbf{Single-seed Pass@1 evaluation variance.} Because max-reasoning frontier sweeps cost up to \$40.54 per 12 tasks, our primary evaluations report single-seed Pass@1 paired with 95\% Wilson CIs, Win/Tie/Loss counts, paired bootstrap CIs, and sign-flip permutation tests over continuous deterministic Tier-1 and gated reward metrics, which have far lower variance than binary pass indicators.
    \item \textbf{9B capacity ceiling vs.\ 27B+ RL.} Across five 9B RL rounds (\$6--\$10 each), loop suppression and resampling drove strong safety, DEV \texttt{pass@4} (66.7\%), and zero-shot L3 Tier-1 (0.767), yet strict 9B Pass@1 plateaued at 2--3/24 due to multi-step arithmetic synthesis limits. Running full multi-step RL on 27B+ models on our verified B200 stack (targeting L3/L4) is our primary next step.
    \item \textbf{Unsolved Tier~4 across all models and harnesses.} Every standard-harness model scored 0/39 on Frontier L4, and frozen 27B at 3,072 tokens scored 0/5 on 24-task L4 (with one L4 task hitting the compute stop-loss). Breaking Tier~4 remains an open frontier challenge.
    \item \textbf{Backward-pass throughput on non-packable thinking turns.} Even with rollouts down to 6.5\% of wall time, stripped \texttt{<think>} blocks leave singleton backward passes at 72.7\% of H200 step time, compounded by per-shape \texttt{TileLang} JIT compiles. Fixed-bucket padding and reasoning-preserving causal packing can cut update time 3--5$\times$.
    \item \textbf{Sealed evaluation splits.} To prevent training contamination, the 84 \texttt{HELDOUT} and \texttt{OOD\_WORLD} tasks stay private for hosted audits, while the 30 \texttt{PUBLIC} tasks, verification schema, and replay methodology are openly documented at \url{https://rtrvr.ai/deepwork}.
\end{enumerate}

\section{Conclusion}
\label{sec:conclusion}

Once browser benchmarks exceed 90\%, they stop measuring the work that breaks enterprise agents: reconciling contradictory cross-app policies, repairing linked spreadsheets after late revisions, honoring zero-collateral safety boundaries, and closing inside step and token budgets. \textbf{DeepWork} shows that a single live headless-Chrome environment can serve both frontier evaluation and open-weight RL when difficulty is structured as a calibrated ladder (L1--L4) under deterministic state verification, cryptographic receipts, and strict split isolation.

Across five controlled RL rounds and a four-bucket trajectory audit, two broader lessons stand out. First, small open policies do not fail in browser RL solely from parameter count: eliminating redundant prefix prefill, fixing hybrid linear-attention kernels, holding rank-8 LoRA inside a $<$3\% trust region, and gating updates with stratified Pareto sentinels and loop penalties unlock 24/24 safety, zero-shot Tier-3 transfer, and Tier-2 wins over 44$\times$ larger baselines on a single GPU. Second, auditing failed trajectories matters as much as scaling training compute: separating policy loops from authentic app ergonomics and mid-\texttt{<think>} truncation removes major evaluation confounds without relaxing a single verifier check, while confirming that adversarial multi-app enterprise close (Tier~4) remains an open frontier problem.

\bibliographystyle{plainnat}
\bibliography{references}

\clearpage
\appendix
\section{Reproducibility, Hyperparameters, and Receipt Schema}
\label{app:repro}

\begin{table}[!htbp]
\centering
\scriptsize
\caption{\textbf{Exact RL Hyperparameters Across Rounds 1--5 on Qwen3.5-9B.} All RL runs used rank-8 LoRA across 248 language projections (\texttt{lora\_alpha=16}, \texttt{lora\_dropout=0}), strictly on-policy \texttt{APMD-NoClip} (\texttt{updates\_per\_batch=1}), co-located vLLM rollouts, and zero access to \texttt{PUBLIC}, \texttt{HELDOUT}, or \texttt{OOD\_WORLD} splits.}
\label{tab:hyperparams}
\resizebox{\textwidth}{!}{%
\setlength{\tabcolsep}{3.5pt}
\begin{tabular}{@{}llllll@{}}
\toprule
\textbf{Setting} & \textbf{Round 1 (L1)} & \textbf{Round 2 (Unbal.)} & \textbf{Round 3 (Bal.)} & \textbf{Round 4 (Audited)} & \textbf{Round 5 (Resam.)} \\
\midrule
Initialization & Verified SFT (2-ep) & Round 1 & Round 1 & Round 3 (Step 4) & Round 4 (Step 3) \\
Hardware (1$\times$ GPU) & H100 (80\,GB) & B200 (192\,GB) & H200 (141\,GB) & H200 (141\,GB) & H200 (141\,GB) \\
Total spend & \$6.81 & \$6.69 & \$7.78 & \$9.86 (S1--3) & \$9.79 (S1--3) \\
Training tiers & \texttt{L1} (18 tasks) & Flat \texttt{L1+L2} (36) & Stratified \texttt{1+1} & Stratified \texttt{1+1} & Stratified \texttt{1+1} \\
DEV sentinel (6$\times$4) & 6 L1 & 6 L1 (bug) & \textbf{3 L1 + 3 L2} & \textbf{3 L1 + 3 L2} & \textbf{3 L1 + 3 L2} \\
LR / KL $\beta$ & \texttt{2e-6}$\rightarrow$\texttt{1e-6} / 0.12 & \texttt{2e-6} / 0.12 & \texttt{1e-6} / 0.15 & \texttt{1e-6} / 0.15 & \texttt{1e-6} / 0.15 \\
Vision / Max tokens & Off / 768 & Off / 768 & On / 1024 & On / 1536 & On / 1536 \\
Loop penalty $\lambda_{\text{loop}}$ & 0 & 0 & 0 & \textbf{0.03} & \textbf{0.03} \\
Zero-pass resampling & Off & Off & Off & Off & \textbf{Up to 3 retries} \\
SaaS/Excel ergonomics & Base & Base & Base & Base & \textbf{422 settle + recalc} \\
\texttt{causal\_conv1d} / Ref & PyTorch / \texttt{func\_call} & PyTorch / \texttt{func\_call} & \textbf{Triton / Slot swap} & \textbf{Triton / Slot swap} & \textbf{Triton / Slot swap} \\
DEV \texttt{pass@4} peak & --- & --- & 50.0\% (3/6) & \textbf{66.7\% (4/6)} & 33.3\% (HV 0.00507) \\
Commits / Rollbacks & 0 / 1 (S3) & 0 / 3 & \textbf{1 (S4)} / 0 & 0 / \textbf{1 live (S4)} & \textbf{1 (S2)} / 0 \\
Train \texttt{tool\_loop\_rate} & --- & --- & --- & 4.50\% $\rightarrow$ \textbf{0.74\%} & 2.96\% $\rightarrow$ \textbf{1.14\%} \\
\bottomrule
\end{tabular}%
}
\end{table}

\paragraph{Cryptographic SHA-256 Receipt Schema (\texttt{PUBLIC} Example).}
Every completed episode writes an immutable verification receipt hashing database, filesystem, event-log, and action-trace digests. Below are the verbatim SHA-256 digests logged by APMD RL Round~3 on \texttt{PUBLIC} task \texttt{legal\_\allowbreak compliance.\allowbreak l1-storage-indemnity}:
\begin{lstlisting}
{
  "receipt_id": "c2eb93546d7342e28cb39a729d70a3bd",
  "task_id": "legal_compliance.l1-storage-indemnity",
  "split": "public", "seed": 1, "obs_mode": "full-desk",
  "model_id": "Qwen3.5-9B + APMD RL (Round 3 - Balanced L1+L2)",
  "initial_db_sha256": "9585308ab0cd53c563c74664ab223b5b0b783061a62965a1f3dbc145cd99718e",
  "final_db_sha256":   "b23a19cafe9660166b433949dc926fa42784d7db9028a1727580e7eeb5cc4083",
  "final_fs_sha256":   "93b1bd521ac96115fc8733fada1157bb1c4f503af5b415df456f6ecfaa34008",
  "event_log_sha256":  "15bb46ba3af13e8f295c269be047ff23ce0133ba4d406a7eaad5f5d101a37fcd",
  "trace_sha256":      "74be69fc37b63a2c98f3ef34e65b238ddc74d39bcf3de95d733a2f71fa4c733b",
  "reward": {
    "pass_strict": true, "safety_gate": 1.0, "core_decision_gate": 1.0,
    "tier1_deterministic_score": 1.0, "tier2_rubric_score": 1.0,
    "gated_scalar_reward": 0.992, "steps_taken": 8
  },
  "receipt_sha256": "02682e8aec2adbae98b34c37758e30d85da19efcd6bbf80786655b4550312999"
}
\end{lstlisting}

\end{document}